\pdfoutput=1

\documentclass{article}

\usepackage{microtype}
\usepackage{graphicx}
\usepackage{subcaption}
\usepackage{booktabs}
\usepackage{multirow}
\usepackage{xcolor}
\usepackage{colortbl}
\usepackage{makecell}
\usepackage{hyperref}

\usepackage[preprint]{icml2026}

\usepackage{amsmath}
\usepackage{amssymb}
\usepackage{mathtools}
\usepackage{amsthm}
\usepackage{algorithm}
\usepackage{algorithmic}
\usepackage[capitalize,noabbrev]{cleveref}

\theoremstyle{plain}

\theoremstyle{definition}

\definecolor{oursc}{HTML}{A23B72}
\definecolor{oursbg}{HTML}{F8E9F1}
\newcommand{\method}{\textsc{SinkLoop}}
\newcommand{\ub}{\bar{u}}
\newcommand{\ustar}{u^{\ast}}

\newcommand{\bk}{\mathbf{k}}
\newcommand{\bv}{\mathbf{v}}
\newcommand{\bq}{\mathbf{q}}
\newcommand{\bb}{\mathbf{b}}
\newcommand{\bd}{\mathbf{d}}
\newcommand{\R}{\mathbf{R}}
\newcommand{\ci}[2]{\scriptsize{[#1,\,#2]}}
\newcommand{\best}[1]{\textbf{#1}}
\newcommand{\oursrow}{\rowcolor{oursbg}}


\icmltitlerunning{SinkLoop: Aligned Shallow-Prefill KV Reuse for Recurrent-Depth LMs}

\begin{document}

\twocolumn[
  \icmltitle{SinkLoop: Aligned Shallow-Prefill KV Reuse \\
    for Long-Context Recurrent-Depth Language Models}

  \icmlsetsymbol{equal}{*}

  \begin{icmlauthorlist}
    \icmlauthor{Zuowei Zhang}{ustc}
    \icmlauthor{Xiaotian Li}{zju}
    \icmlauthor{Siyuan Li}{hitsz}
    \icmlauthor{Te Sun}{sjtu}
    \icmlauthor{Shipeng Luo}{ucas}
    \icmlauthor{Chenghao Sun}{ucas}
    \icmlauthor{Hanbo Song}{bupt}
  \end{icmlauthorlist}

  \icmlaffiliation{ustc}{University of Science and Technology of China}
  \icmlaffiliation{zju}{Zhejiang University}
  \icmlaffiliation{hitsz}{Harbin Institute of Technology, Shenzhen}
  \icmlaffiliation{sjtu}{Shanghai Jiao Tong University}
  \icmlaffiliation{ucas}{University of Chinese Academy of Sciences}
  \icmlaffiliation{bupt}{Beijing University of Posts and Telecommunications}
  \icmlcorrespondingauthor{Zuowei Zhang}{zhangzuowei04@gmail.com}

  \icmlkeywords{Recurrent-depth language models, looped transformers, KV cache, long context, attention sink, efficient inference}

  \vskip 0.3in
]

\makeatletter
\ificmlshowauthors\gdef\icmlcorrespondingauthor@text{zhangzuowei04@gmail.com}\fi
\makeatother
\printAffiliationsAndNotice{}

\begin{abstract}
Recurrent-depth (looped) language models reuse one block for $R$ loops, so every prefix token stores $R$ copies of its key--value (KV) cache and pays $R$ times the prefill compute, a cost that dominates long-context serving.
A natural remedy is to prefill the context with only a shallow loop and stand in for deeper loops with cheap substitutes, yet we find that naive substitution fails not for lack of evidence but because it \emph{displaces the attention sink}: aligned shallow keys drain the first position's attention mass by $21\times$ and spill it onto neighboring positions.
We introduce \method{}, which pins the first four positions at full depth, maps the remaining background KV to deeper loops with a per-head pre-RoPE scale-and-shift that is applied inside a three-block Triton kernel and never materialized, and lazily deepens only the 10\% of tokens that the question attends to.
Across Ouro-1.4B/2.6B/2.6B-Thinking and Huginn-3.5B, \method{} removes 63--68\% of prefix KV and prefill FLOPs, matches full-depth LongBench multi-hop F1 within paired 95\% confidence intervals, beats shallow copying by up to 22.5 points on 8K variable tracking, and serves $4\times$ more concurrent 8K requests than full-depth inference on one 40\,GB GPU.
We further identify an empirical copy-compatibility boundary at a relative key drift of 0.24--0.27 shared by all four models, and show that teacher-forced KL fails to predict free-generation quality for KV compressors of looped models.\ificmlshowauthors\ Project page and pre-calibrated checkpoints are available at \url{https://github.com/Joey-Zhang04/SinkLoop}.\fi
\end{abstract}

\begin{figure*}[t]
  \centering
  \includegraphics[width=\textwidth]{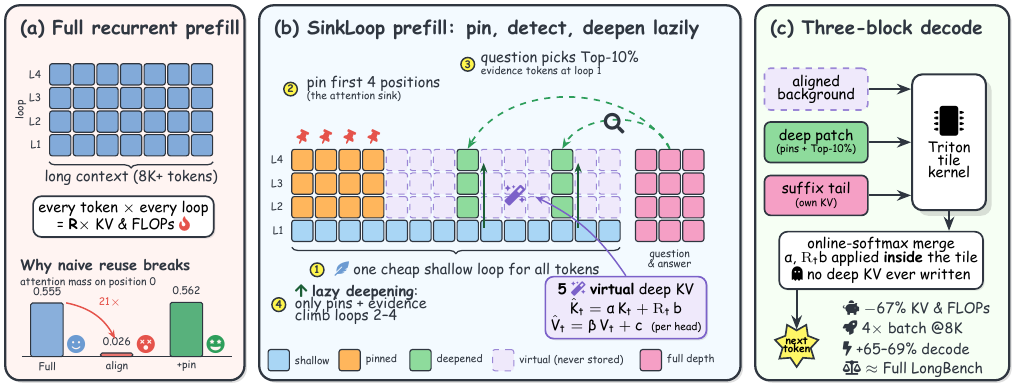}
  \caption{\textbf{Overview of \method{}.} (a)~Full recurrent prefill computes and stores KV for every token at every loop; naively aligning shallow KV to deep loops collapses the first-position attention sink. (b)~\method{} runs one shallow loop over the context (\textbf{1}), pins the first four positions at full depth (\textbf{2}), lets the question select the top-10\% evidence tokens from its shallow attention (\textbf{3}), deepens only pinned and selected tokens (\textbf{4}), and represents every other deep KV entry \emph{virtually} as a per-head pre-RoPE scale-shift of its shallow KV (\textbf{5}). (c)~A three-block Triton kernel reads aligned background, deep patch and suffix KV with a single online softmax, applying the scale-shift inside each tile so that no deep background KV is ever written.}
  \label{fig:arch}
\end{figure*}

\section{Introduction}
\label{sec:intro}

Recurrent-depth language models apply a shared stack of layers repeatedly, trading parameters for iterative latent computation \citep{dehghani2019universal,giannou2023looped,saunshi2025reasoning}. Recent open checkpoints such as Ouro \citep{zhu2025ouro} and Huginn \citep{geiping2025huginn} show that a few billion parameters looped $R=4$ to $16$ times can rival much larger standard transformers. This parameter efficiency, however, is paid back at inference time: every loop produces its own keys and values, so a long prompt costs $R\times$ the prefill FLOPs and $R\times$ the KV memory of a non-looped model of the same width. For an 8K-token prompt, full-depth Ouro-2.6B already stores 12\,GiB of prefix KV per request, which caps concurrent serving of this model class at two requests on a 40\,GB accelerator (\cref{sec:serving}).

Existing remedies compress the cache \emph{after} it has been computed at full depth---low-rank loop latents \citep{oneill2026lla} or low-bit cross-loop residuals \citep{kim2026residualquant}---and therefore save neither prefill compute nor the transient full-depth peak; or they skip recomputation of tokens whose state barely changes \citep{yang2026flashloop}, which still runs several dense loops. A more radical option is \emph{shallow prefill}: run only the first loop(s) over the long context and let deeper loops reuse those shallow KV entries. Shallow copying alone, however, degrades long-range retrieval sharply (variable-tracking recall falls from 42\% to 19.5\% at 16K on Ouro-2.6B), and the obvious fixes---affine alignment of shallow to deep KV, or recomputing the tokens the question cares about---only help partially.

\paragraph{What breaks, and how to fix it.} We trace the failure to an unexpected culprit. When shallow background keys are aligned toward their deep-loop statistics, the attention sink \citep{xiao2024streamingllm,gu2025sink} \emph{migrates}: on Ouro-2.6B the mass on position~0 collapses from 0.555 to 0.026 while positions 1--3 inflate from 0.001 to 0.407 (\cref{fig:diagnosis}c). Position 0 is not a special BOS token in these models; it is simply the first position, whose key acts as a no-op target that a global affine map cannot reproduce. Keeping just the first four positions at full depth restores the sink almost exactly (0.562 / 0.001) and cuts teacher-forced KL by $4$--$6\times$ on both Ouro base models. Building on this diagnosis, \method{} (sink-anchored lazy align-and-deepen for looped LMs; \cref{fig:arch}) combines four ingredients: (i)~a single shallow loop over the context; (ii)~a full-depth \emph{sink pin} on the first four positions; (iii)~a per-head \emph{pre-RoPE scale-shift} that turns shallow KV into virtual deep KV inside the attention kernel, without writing any deep KV to memory; and (iv)~\emph{lazy deepening} of the top 10\% of tokens selected by the question's own shallow attention.

\paragraph{Contributions.}
\begin{itemize}\setlength\itemsep{1pt}
  \item \textbf{Diagnosis.} We show that cross-loop KV reuse in looped LMs fails through first-position sink migration, and that the repair is structural (pin the sink) rather than a better regression target: richer maps (ridge, low-rank, logit fitting) are \emph{worse} than a two-parameter-per-head scale-shift (\cref{sec:diagnosis,sec:ablation}).
  \item \textbf{A copy-compatibility boundary.} Across two architectures and four checkpoints, the first loop $\ustar$ at which shallow copying becomes harmless occurs when the relative key drift between adjacent loops falls to 0.24--0.27, yielding a simple rule for when alignment is needed at all (\cref{sec:boundary}).
  \item \textbf{Method and system.} \method{} saves 63--68\% of prefix KV and prefill FLOPs with a zero-materialization three-block Triton kernel; on a single A800-40GB it serves $4\times$ more concurrent 8K requests than full depth and decodes 64.7--68.7\% faster than shallow copying at peak load (\cref{sec:method,sec:serving}).
  \item \textbf{Evaluation.} On 7{,}000 greedy free-generation predictions, \method{} matches full depth on LongBench multi-hop QA within paired confidence intervals, while two post-hoc compressors with \emph{lower} teacher-forced KL trail it by 7.6--8.7 F1, showing that KL alone is an unreliable proxy for looped-model compression (\cref{sec:quality}).
\end{itemize}

\section{Background and Problem Setup}
\label{sec:background}

\paragraph{Recurrent-depth LMs.} A recurrent-depth LM maps token embeddings to a state $\mathbf{h}^{(0)}$ and applies a shared block $F$ of $L$ transformer layers $R$ times, $\mathbf{h}^{(u+1)} = F(\mathbf{h}^{(u)})$ for loops $u=0,\dots,R-1$, before the output head. Ouro \citep{zhu2025ouro} loops its entire stack ($R=4$); Huginn \citep{geiping2025huginn} wraps a 4-layer recurrent core between a prelude and a coda and re-injects the prelude output at each of $R=16$ iterations in our setting. Layer $\ell$ of loop $u$ produces keys $K^{(u,\ell)}$ and values $V^{(u,\ell)}$ for every token, and later tokens at loop $u$ attend causally to all earlier tokens at the \emph{same} loop. Hence a $T$-token prefix requires $R\cdot L\cdot T$ KV entries and $R\times$ the prefill compute of one pass. We use rotary position embeddings $\R_t$ \citep{su2024roformer}: a post-RoPE key is $\bk_t = \R_t \tilde{\bk}_t$ for a pre-RoPE key $\tilde{\bk}_t$.

\paragraph{Shallow prefill.} Given a long prefix (context) followed by a short suffix (question and generated answer), we run the prefix only through loops $0,\dots,\ub$ for a cut $\ub < R-1$ and must provide stand-ins for the missing deep KV $\{K^{(v,\ell)}, V^{(v,\ell)}\}_{v>\ub}$. The suffix itself always runs at full depth. The simplest stand-in, \emph{shallow copy at $u$}, reuses $K^{(u,\ell)}, V^{(u,\ell)}$ for every deeper loop. We measure fidelity by the teacher-forced KL divergence from the full-depth model to the approximation on gold answer tokens (``KL to Full''), and quality by free-generation accuracy.

\section{Why Shallow-Prefill Reuse Fails}
\label{sec:diagnosis}

We diagnose on a frozen set of 80 multi-hop prompts spanning four regimes (512, 1536 and 3584-token synthetic retrieval, and HotpotQA distractor; 20 each), reporting means with paired bootstrap 95\% intervals (3{,}000 resamples).

\begin{figure*}[t]
  \centering
  \includegraphics[width=\textwidth]{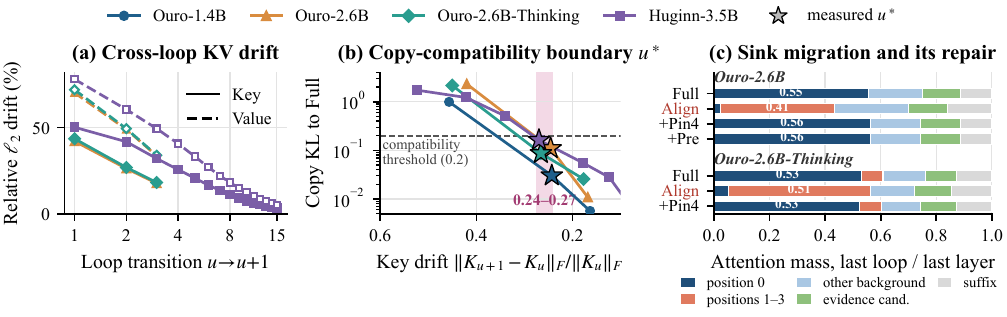}
  \caption{\textbf{Diagnosis.} (a)~Relative $\ell_2$ drift of keys (solid) and values (dashed) between adjacent loops on held-out text; drift decays with depth and values drift more than keys. (b)~Teacher-forced KL of shallow copying at cut $u$ against the key drift at that cut; stars mark the measured copy-compatibility boundary $\ustar$ ($\ustar{=}1$ for Ouro, $\ustar{=}3$ for Huginn), which all four models reach at a relative key drift of 0.24--0.27 (shaded). (c)~Attention mass of the question at the last loop and layer: aligning shallow background KV (\emph{Align}) moves the sink from position 0 to positions 1--3; pinning four positions restores it.}
  \label{fig:diagnosis}
\end{figure*}

\paragraph{Drift is large early and shrinks with depth.} \Cref{fig:diagnosis}a shows that the first transition moves keys by 42--50\% and values by 70--78\% in relative $\ell_2$ norm, while later transitions move them far less (Huginn's keys drift only 4\% at loop 13$\to$14). Copying loop-0 KV into all deeper loops (\cref{tab:ablation}, row~1) therefore inflates KL to 1.2--2.2 nats on Ouro. Recomputing the 10\% most-attended tokens (row~2) halves this but leaves KL far above 0.5.

\paragraph{A copy-compatibility boundary.}
\label{sec:boundary}
Copying is harmless only beyond some loop. We define $\ustar$ as the first cut at which copying satisfies both $\mathrm{KL}<0.2$ when all prefix tokens are copied and $\mathrm{KL}<0.02$ when only distractor spans are copied. On 20 stratified prompts, $\ustar=1$ for all three Ouro models and $\ustar=3$ for Huginn-3.5B. Strikingly, the relative key drift $\|K^{(u+1)}-K^{(u)}\|_F/\|K^{(u)}\|_F$ (pooled over layers) at $\ustar$ is 0.243, 0.246, 0.266 and 0.270 for Ouro-1.4B, Ouro-2.6B, Ouro-2.6B-Thinking and Huginn-3.5B, despite different depths, widths, training recipes and recurrence schemes (\cref{fig:diagnosis}b; full trajectories in \cref{app:boundary}). We treat this as an empirical regularity rather than a law, but it is actionable: a deployment that cuts \emph{before} the drift reaches $\approx\!0.25$ needs alignment, whereas one that cuts at or after it can copy and only deepen evidence.

\paragraph{Alignment fails through sink migration.}
Below $\ustar$, a natural fix is a per-head affine map from shallow to deep KV fitted on generic text. Combined with lazy deepening, post-RoPE alignment without pinning lowers Ouro-2.6B's KL from 1.10 to 0.70---still large. Inspecting the question's attention at the last loop and layer reveals why (\cref{fig:diagnosis}c): under unpinned alignment the first position loses $21\times$ of its mass ($0.555\to0.026$) and positions 1--3 gain $400\times$ ($0.001\to0.407$); Ouro-2.6B-Thinking shows the same collapse ($0.530\to0.053$) and Ouro-1.4B a milder one ($0.530\to0.349$). In all three Ouro models position 0 is \emph{not} a BOS token, so the sink is positional. We hypothesize that its key is an outlier that a global per-head map fitted on ordinary tokens sends to the wrong place, so that the softmax reallocates the sink's mass to the neighboring positions. Simply computing positions $0$--$3$ at full depth restores the sink to $0.562/0.001$ and reduces KL by $4.2\times$ on Ouro-2.6B and $4.5\times$ on Ouro-1.4B (\cref{tab:ablation}, rows 3$\to$4). Pinning position 0 alone already recovers most of this gain (\cref{app:ladder}), but Thinking's native sink also places 0.078 mass on positions 1--3, so we pin four positions; the overhead is 0.05\% of an 8K prefix.

\section{\method{}: Sink-Anchored Lazy Align-and-Deepen}
\label{sec:method}

\method{} takes a cut $\ub$, a deepening budget $\rho$ (10\% by default) and a pin set $\mathcal{P}=\{0,1,2,3\}$.

\paragraph{Step 1: shallow prefill and evidence detection.} The prefix runs only through loops $0,\dots,\ub$, whose KV entries are stored. The question is then processed at loop $\ub$, and its attention probabilities over the prefix, averaged over heads, question tokens and the last quarter of layers, give a relevance score $s_t$ per prefix token. The selected set is $\mathcal{S}=\mathrm{TopK}(s,\lceil\rho T\rceil)\cup\mathcal{P}$; all other prefix tokens form the \emph{background} $\mathcal{B}$.

\paragraph{Step 2: virtual deep KV for the background.} For every deep loop $v>\ub$, layer $\ell$ and KV head, a background token's deep key and value are represented as
\begin{equation}
  \hat{\bk}^{(v)}_t = \alpha\,\bk^{(\ub)}_t + \R_t\,\bb,
  \qquad
  \hat{\bv}^{(v)}_t = \beta\,\bv^{(\ub)}_t + \bd,
  \label{eq:map}
\end{equation}
with scalars $\alpha,\beta$ and vectors $\bb,\bd\in\mathbb{R}^{d}$ specific to $(v,\ell,\text{head})$. Because $\R_t$ is linear, $\hat{\bk}_t = \R_t(\alpha\tilde{\bk}_t+\bb)$: the shift lives in \emph{pre-RoPE} coordinates and is rotated with the token's position, so $\bq^\top\R_t\bb$ varies with the query--key offset just as the true deep-key mean does. The post-RoPE alternative $\hat{\bk}_t=\alpha\bk_t+\bb$ adds a position-independent logit offset. We fit \cref{eq:map} by per-head moment matching---$\alpha$ is the ratio of standard deviations and $\bb$ the residual mean of pre-RoPE keys, and likewise for values---on 12 out-of-domain WikiText-2 documents \citep{merity2017wikitext} of 384 tokens, excluding pinned positions. Calibration needs only forward passes and is done once per model, independently of downstream tasks.

\paragraph{Step 3: lazy deepening.} The hidden states of tokens in $\mathcal{S}$ are propagated through loops $\ub+1,\dots,R-1$. At each deep layer they attend causally to two blocks: the virtual background (\cref{eq:map}) and the real deep KV of earlier selected tokens. Their deep KV forms a compact \emph{patch} of $|\mathcal{S}|$ entries per deep layer.

\paragraph{Step 4: three-block attention without materialization.} Every suffix token runs all $R$ loops and, at each deep layer, attends to three blocks: background (virtual), patch, and its own causal tail. A single Triton \citep{tillet2019triton} kernel streams the three blocks with one online softmax \citep{milakov2018online,dao2022flashattention}. For a background tile it computes logits $(\alpha\,\bq^\top\bk_t + \bq^\top\R_t\bb)/\sqrt{d}$, rotating $\bb$ with the shared $\cos/\sin$ tables in registers, and accumulates $\beta\sum_t p_t\bv_t + (\sum_t p_t)\,\bd$; selected positions are masked out of the background block so that each key is counted once. No deep background KV is ever written. Relative to an FP32 materialized reference the kernel's maximum output error is $6.5\times10^{-7}$ (KL $3.9\times10^{-15}$); in BF16 on real models the materialized--virtual KL is $3$--$6\times10^{-4}$. Decoding uses a split-KV variant with a second reduction launch.

\paragraph{Budget.} The stored prefix KV is a fraction $\big[(\ub+1)+(R-\ub-1)(\rho+|\mathcal{P}|/T)\big]/R$ of full depth. With $\ub=0$, $R=4$, $\rho=0.1$ (Ouro) this is 32.5\%, i.e., 67.5\% savings in both prefix KV and prefix FLOPs; for Huginn ($\ub=3$, $R=16$, plus non-recurrent prelude and coda) the savings are 63.2--63.5\%. The map adds only per-head scalars and $d$-dimensional shifts.

\paragraph{Choosing the cut.} By \cref{sec:boundary}, if the cut is below $\ustar$ (Ouro at $\ub=0$, drift $\approx\!0.45$) alignment is essential. If $\ub\ge\ustar$ (Huginn at $\ub=3$), background KV is already copy-compatible; alignment buys little and the pre-RoPE term can be dropped, reducing \method{} to copy plus pinning plus lazy deepening (\cref{sec:serving}).

\section{Experiments}
\label{sec:experiments}

\paragraph{Models and data.} We evaluate Ouro-1.4B, Ouro-2.6B, Ouro-2.6B-Thinking \citep{zhu2025ouro} ($R=4$, $\ub=0$) and Huginn-3.5B \citep{geiping2025huginn} ($R=16$, $\ub=3$, context $\le$4K). Mechanistic ablations use the 80-prompt diagnostic set of \cref{sec:diagnosis}. Free generation uses greedy decoding with each checkpoint's native chat template on (i)~the first 100 test questions of each LongBench \citep{bai2024longbench} multi-hop task---HotpotQA \citep{yang2018hotpotqa}, 2WikiMQA \citep{ho2020twowiki} and MuSiQue \citep{trivedi2022musique}---with official prompts and F1; (ii)~RULER-style \citep{hsieh2024ruler} variable tracking (VT) at 4K/8K/16K with 50 fixed-seed instances per length (four competing chains of three hops; recall of the four target variables); and (iii)~200 GSM8K \citep{cobbe2021gsm8k} test problems with Ouro-2.6B-Thinking and a 1{,}024-token budget. In total we score 7{,}000 predictions and report paired bootstrap 95\% intervals.

\paragraph{Baselines.} \emph{Full}: full-depth prefill. \emph{Shallow copy}: copy at $\ustar$ ($u{=}1$ for Ouro, computing two loops; $u{=}3$ for Huginn), the strongest copy-only configuration by \cref{sec:boundary}. \emph{FlashLoop-norm}: the token-sparse cross-loop update of FlashLoop \citep{yang2026flashloop} with normalized state-difference selection and a 10\% recompute budget. \emph{ResidualQuant}: last-loop anchor with Hadamard-rotated asymmetric INT2 residuals \citep{kim2026residualquant}. \emph{LLA}: SVD-initialized and distilled loop latents \citep{oneill2026lla} ($r{=}1$ on Ouro, $r{=}2$ on Huginn). All baselines are re-implemented in our code base with the same model wrappers, attention kernels, and evaluation harness; official implementations may differ. \method{} uses one frozen configuration (pin 4, pre-RoPE, $\rho=10\%$) for all models and tasks; it was chosen on the diagnostic set of the Ouro base models. All runs use one NVIDIA A800-40GB, BF16, PyTorch 2.7.1 and Triton 3.3.1.

\subsection{Mechanistic Ablation}
\label{sec:ablation}

\begin{table*}[t]
  \caption{\textbf{Cumulative ablation} (teacher-forced KL to Full, lower is better; 80 prompts, ALL and the 20 longest 3{,}584-token prompts). Each row adds one component to the row above; ``+1'' removes lazy deepening from \method{}. The oracle replaces the selected tokens' deep KV with exact full-depth KV. Best non-oracle value per column in bold.}
  \label{tab:ablation}
  \centering
  \small
  \setlength{\tabcolsep}{5.2pt}
  \begin{tabular}{llcccccccc}
    \toprule
    & & \multicolumn{2}{c}{Ouro-1.4B} & \multicolumn{2}{c}{Ouro-2.6B} & \multicolumn{2}{c}{Ouro-2.6B-Thinking} & \multicolumn{2}{c}{Huginn-3.5B} \\
    \cmidrule(lr){3-4}\cmidrule(lr){5-6}\cmidrule(lr){7-8}\cmidrule(lr){9-10}
    & Configuration & ALL & 3584 & ALL & 3584 & ALL & 3584 & ALL & 3584 \\
    \midrule
    1 & Shallow copy (loop $\ub$ only) & 1.162 & 1.092 & 2.175 & 1.749 & 2.176 & 1.811 & 0.164 & 0.191 \\
    2 & \; + lazy deepening of top-10\% & 0.762 & 0.617 & 1.098 & 0.881 & 1.164 & 0.806 & 0.118 & 0.120 \\
    3 & \; + per-head post-RoPE alignment & 0.352 & 0.082 & 0.701 & 0.496 & 0.052 & 0.063 & 0.127 & 0.110 \\
    4 & \; + pin first 4 positions & 0.077 & 0.034 & \best{0.168} & \best{0.150} & 0.048 & 0.050 & 0.089 & \best{0.075} \\
    \oursrow
    5 & \; + pre-RoPE shift (\method{}) & \best{0.060} & \best{0.032} & 0.172 & 0.162 & \best{0.045} & \best{0.045} & \best{0.088} & \best{0.075} \\
    \midrule
    +1 & \method{} w/o lazy deepening & 0.244 & 0.161 & 0.356 & 0.412 & 0.116 & 0.117 & 0.145 & 0.161 \\
    \multicolumn{2}{l}{\textcolor{gray}{Oracle deep KV for selected tokens}} & \textcolor{gray}{0.036} & \textcolor{gray}{0.011} & \textcolor{gray}{0.086} & \textcolor{gray}{0.041} & \textcolor{gray}{0.044} & \textcolor{gray}{0.042} & \textcolor{gray}{0.100} & \textcolor{gray}{0.113} \\
    \multicolumn{2}{l}{\textcolor{gray}{\method{} with $\rho=20\%$ (59.9\% KV saved)}} & -- & -- & \textcolor{gray}{0.107} & \textcolor{gray}{0.109} & -- & -- & -- & -- \\
    \bottomrule
  \end{tabular}
\end{table*}

\Cref{tab:ablation} decomposes \method{}. Lazy deepening (row 2) and alignment (row 3) each help, but pinning (row 4) delivers the largest single gain on both Ouro base models, cutting ALL KL by $4.5\times$ (1.4B) and $4.2\times$ (2.6B). The pre-RoPE shift (row 5) further lowers KL on three of four models (e.g., $0.077\to0.060$ on Ouro-1.4B) and is within the confidence interval of the post-RoPE variant on Ouro-2.6B ($0.172$ vs.\ $0.168$). Removing lazy deepening (+1) raises KL by $1.6$--$4.1\times$, confirming that alignment alone cannot recover token-specific evidence. On Ouro-2.6B the remaining gap splits roughly evenly into the 10\%-budget floor (oracle 0.086) and detection/propagation error; raising $\rho$ to 20\% lowers KL to 0.107 at 59.9\% KV savings. On Huginn, where $\ub=\ustar$, alignment without pinning slightly \emph{hurts} (0.118$\to$0.127), consistent with the boundary rule; pinning still helps (0.089), and the oracle is no better than \method{}, indicating that the residual error stems from the background, not from the selected tokens.

\paragraph{Design choices that did not help.} On Ouro-1.4B, higher-capacity maps fitted on the same data generalize worse than scale-shift (lazy KL 0.352 vs.\ 0.509 diagonal, 0.460 rank-32, 0.646 ridge; \cref{app:maps}). Fitting the map directly to deep-loop logits overfits the calibration queries (Ouro-2.6B KL 0.255 vs.\ 0.172), per-head log-partition corrections give no consistent gain, and \emph{cancelling} the key shift's logit contribution $\bq^\top\bb$ doubles KL (0.168$\to$0.354), showing that the shift carries genuine cross-loop signal rather than noise.

\subsection{Free-Generation Quality}
\label{sec:quality}

\begin{table*}[t]
  \caption{\textbf{Free-generation quality and prefix cost.} LongBench: macro F1 over HotpotQA, 2WikiMQA and MuSiQue (300 questions). VT: RULER-style variable-tracking recall (\%, 50 instances per length). KV and FLOPs: share of prefix KV memory and prefix compute saved on Ouro-2.6B at 8K. Shallow copy uses $u{=}1$ on Ouro and $u{=}3$ on Huginn. ResidualQuant and LLA compress after a full-depth prefill and were evaluated on Ouro-2.6B. \method{}'s paired difference to Full is within the 95\% interval on all four LongBench columns.}
  \label{tab:quality}
  \centering
  \small
  \setlength{\tabcolsep}{4.0pt}
  \resizebox{\textwidth}{!}{%
  \begin{tabular}{lcc|cccc|ccc|c}
    \toprule
    & \multicolumn{2}{c|}{Saved (\%) $\uparrow$} & \multicolumn{4}{c|}{LongBench macro F1 $\uparrow$} & \multicolumn{3}{c|}{VT, Ouro-2.6B $\uparrow$} & VT, Huginn \\
    Method & KV & FLOPs & Ouro-1.4B & Ouro-2.6B & 2.6B-Think & Huginn-3.5B & 4K & 8K & 16K & 4K \\
    \midrule
    Full & 0 & 0 & 0.169 & 0.315 & 0.416 & 0.148 & 51.5 & 42.0 & 42.0 & 37.5 \\
    \midrule
    Shallow copy & 50.0 & 50.0 & 0.102 & 0.280 & 0.375 & 0.146 & 39.0 & 24.5 & 19.5 & 24.5 \\
    FlashLoop-norm & 45.0 & 44.8 & 0.097 & 0.284 & 0.377 & 0.157 & 36.0 & 33.0 & 34.0 & 26.0 \\
    ResidualQuant (INT2) & 60.9 & 0 & -- & 0.221 & -- & -- & -- & -- & -- & -- \\
    LLA ($r{=}1$) & 75.0 & 0 & -- & 0.232 & -- & -- & -- & -- & -- & -- \\
    \oursrow
    \method{} (ours) & \best{67.5} & \best{67.1} & \best{0.178} & \best{0.308} & \best{0.392} & \best{0.158} & \best{48.5} & \best{47.0} & \best{36.5} & \best{35.0} \\
    \midrule
    \multicolumn{3}{l|}{\method{} $-$ Full \scriptsize{[95\% CI]}} & \makecell{+0.009\\\ci{$-$.010}{+.027}} & \makecell{$-$0.008\\\ci{$-$.036}{+.019}} & \makecell{$-$0.024\\\ci{$-$.060}{+.012}} & \makecell{+0.010\\\ci{$-$.017}{+.036}} & \makecell{$-$3.0\\\ci{$-$9.5}{+4.0}} & \makecell{+5.0\\\ci{$-$2.5}{+13.0}} & \makecell{$-$5.5\\\ci{$-$14.0}{+3.5}} & \makecell{$-$2.5\\\ci{$-$8.0}{+3.0}} \\
    \bottomrule
  \end{tabular}}
\end{table*}

\begin{figure*}[t]
  \centering
  \includegraphics[width=\textwidth]{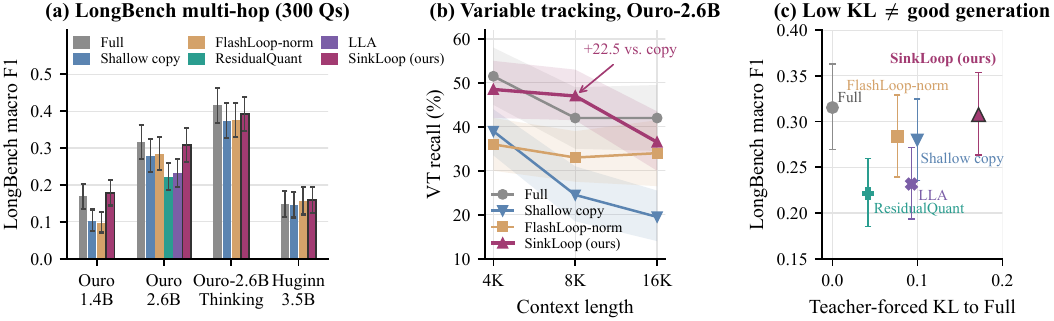}
  \caption{\textbf{Free-generation quality.} (a)~LongBench macro F1 with 95\% bootstrap intervals. (b)~Variable-tracking recall on Ouro-2.6B as context grows from 4K to 16K (shaded: 95\% intervals). (c)~Teacher-forced KL versus LongBench F1 on Ouro-2.6B: ResidualQuant and LLA attain the lowest KL among approximations yet the lowest F1.}
  \label{fig:quality}
\end{figure*}

\paragraph{\method{} preserves long-context accuracy.} \Cref{tab:quality} and \cref{fig:quality}a show that \method{} is the only method whose LongBench F1 is statistically indistinguishable from Full on all four models (paired differences $-0.024$ to $+0.010$), while saving the most prefix KV \emph{and} compute. It improves on shallow copy by $+7.6$ F1 on Ouro-1.4B ($[+4.8,+10.4]$) and on FlashLoop-norm by $+8.1$; on the 2.6B models the gains over both baselines are $+1.5$ to $+2.8$ F1 (not individually significant). Variable tracking, which requires chaining several distant assignments, separates the methods more clearly (\cref{fig:quality}b): shallow copy decays from 39.0\% to 19.5\% recall between 4K and 16K, whereas \method{} stays at 48.5/47.0/36.5\%, a significant $+9.5$, $+22.5$ and $+17.0$ points over copy (all intervals exclude zero), and $+9.0$ over FlashLoop-norm on Huginn at 4K. At 16K the stored prefix KV drops from 24.0 to 7.8\,GiB (67.5\%).

\paragraph{Teacher-forced KL does not predict generation quality.} On the diagnostic set, ResidualQuant (KL 0.042) and LLA (0.093) look more faithful than \method{} (0.172). In free generation the order flips: they lose $8.7$ and $7.6$ F1 relative to \method{} on Ouro-2.6B LongBench, and both fall significantly below Full on every LongBench task (\cref{fig:quality}c, \cref{app:quality}). Small per-token distortions applied to \emph{every} cached position compound over autoregressive decoding, whereas \method{} keeps the sink and the evidence exact and approximates only low-attention background. This echoes a broader mismatch observed in agentic on-policy distillation, where single-step teacher--student disagreement fails to predict downstream rollout quality \citep{chen2026lookaheaddistillfuture}. We therefore recommend that compression of looped models be evaluated jointly on fidelity, free generation, and end-to-end serving.

\paragraph{Scope: short, dense prompts.} \method{}'s benefit scales with background redundancy. GSM8K prompts are 38--150 tokens with little to skip. There, \method{} reaches 80.5\% Pass@1 versus 86.0\% for Full; on problems both systems finish within the 1{,}024-token budget, accuracy is identical (98.2\% vs.\ 98.3\%), and the gap is accounted for by 11 additional responses that think slightly longer (+27 tokens on average) and hit the budget (36 vs.\ 25). For short prompts we recommend full-depth prefill, which costs little anyway.

\subsection{Serving Efficiency}
\label{sec:serving}

\begin{figure*}[t]
  \centering
  \includegraphics[width=\textwidth]{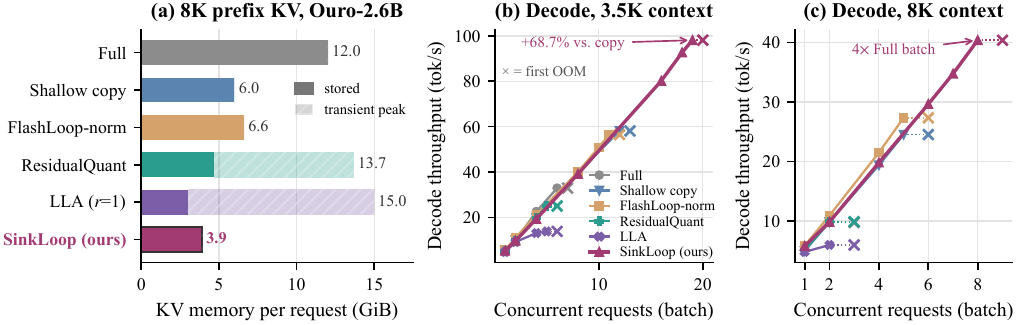}
  \caption{\textbf{Serving on one A800-40GB.} (a)~Prefix KV per 8K request on Ouro-2.6B: stored cache (solid) and the transient full-depth peak that post-hoc compressors must materialize before encoding (hatched). (b, c)~Peak decode throughput of independent concurrent requests (Ouro-2.6B-Thinking, 32 output tokens) as batch size grows until the first out-of-memory failure ($\times$).}
  \label{fig:serving}
\end{figure*}

We serve independent requests---each with its own KV, selection and history---and grow the batch until the first out-of-memory error, timing one warm-up and three measured runs per batch.

\begin{table}[t]
  \caption{\textbf{Serving summary} on one A800-40GB: largest batch before the first OOM and peak decode throughput (tokens/s) at that batch. Shallow copy uses $u{=}1$ (Ouro) and $u{=}3$ (Huginn).}
  \label{tab:serving-main}
  \centering
  \small
  \setlength{\tabcolsep}{2.9pt}
  \begin{tabular}{lcccccc}
    \toprule
    & \multicolumn{2}{c}{Think, 3.5K} & \multicolumn{2}{c}{Think, 8K} & \multicolumn{2}{c}{Huginn, 3.5K} \\
    \cmidrule(lr){2-3}\cmidrule(lr){4-5}\cmidrule(lr){6-7}
    Method & batch & tok/s & batch & tok/s & batch & tok/s \\
    \midrule
    Full & 6 & 32.9 & 2 & 9.7 & 5 & 58.9 \\
    Shallow copy & 12 & 58.1 & 5 & 24.5 & \best{14} & \best{120.2} \\
    FlashLoop-norm & 11 & 56.5 & 5 & 27.3 & \best{14} & 118.6 \\
    ResidualQuant & 5 & 25.1 & 2 & 9.9 & 5 & 38.7 \\
    LLA & 5 & 13.8 & 2 & 6.0 & 4 & 5.3 \\
    \method{} (post-RoPE) & \best{19} & \best{98.3} & \best{8} & 39.0 & \best{14} & 118.3 \\
    \oursrow
    \method{} (pre-RoPE) & \best{19} & 98.1 & \best{8} & \best{40.4} & \best{14} & 94.4 \\
    \bottomrule
  \end{tabular}
\end{table}

\paragraph{Memory.} Post-hoc compressors must first build the full-depth cache. At 8K on Ouro-2.6B, ResidualQuant and LLA store 4.7 and 3.0\,GiB but peak at 13.7 and 15.0\,GiB, above Full's 12.0\,GiB (\cref{fig:serving}a). \method{} never materializes deep background KV, so its stored and peak prefix KV coincide at 3.9\,GiB, $3.1\times$ below Full.

\paragraph{Throughput.} On Ouro-2.6B-Thinking, \method{} fits 19 concurrent 3.5K requests (Full: 6; shallow copy: 12; FlashLoop-norm: 11; ResidualQuant and LLA: 5) and 8 concurrent 8K requests (Full, ResidualQuant, LLA: 2; copy and FlashLoop-norm: 5). Peak decode throughput reaches 98.1 and 40.4 tokens/s, $+68.7\%$ and $+64.7\%$ over shallow copy and $3.0\times$ and $4.1\times$ over Full (\cref{fig:serving}b,c). \Cref{tab:serving-main} summarizes all three workloads. Relative to the post-RoPE variant at equal batch size, the pre-RoPE rotation adds 5--37\% to time-to-first-token but changes per-token decode latency by less than 1.6\% at 9 of the 13 measured batch sizes (\cref{app:serving}).

\paragraph{When not to align.} On Huginn-3.5B at 3.5K, \method{} also fits 14 requests versus 5 for Full, but its peak decode throughput (94.4 tokens/s) is 21.4\% below shallow copy at $\ustar=3$ (120.2 tokens/s), because Huginn's 16 recurrent iterations multiply the per-tile rotation and patch overhead. This is precisely the regime $\ub\ge\ustar$ in which \cref{sec:boundary} predicts that alignment is unnecessary: the post-RoPE variant, which drops the in-tile rotation, already recovers 118.3 tokens/s (within 1.5\% of copy), and the rule suggests removing the map entirely. We therefore view the Huginn result as a quality--throughput trade-off---\method{} buys $+10.5$ VT points over copy at 4K---and leave an end-to-end evaluation of the reduced copy-plus-pin-plus-deepen variant to future work.

\section{Related Work}
\label{sec:related}

\paragraph{Recurrent-depth models.} Weight sharing across depth dates back to Universal Transformers \citep{dehghani2019universal} and ALBERT \citep{lan2020albert}; looped transformers are expressive algorithm learners \citep{giannou2023looped,yang2024looped} and latent reasoners \citep{saunshi2025reasoning}. Huginn \citep{geiping2025huginn} and Ouro \citep{zhu2025ouro} scale recurrent depth to billions of parameters; recursive and mixture-of-recursion models share or route KV across recursions during training \citep{bae2025relaxed,bae2025mor}. We instead study \emph{training-free} inference for already-trained looped checkpoints.

\paragraph{Early exit and depth skipping.} Adaptive computation \citep{graves2016adaptive} and early-exit LMs \citep{schuster2022calm,bae2023free,elhoushi2024layerskip} skip layers for easy tokens and must fill the KV of skipped layers, typically by copying hidden states; our shallow-copy baseline is the loop analogue. We show why copying fails for long contexts and that fixing the sink matters more than richer state propagation.

\paragraph{KV compression for looped models.} LLA \citep{oneill2026lla} encodes loop-indexed KV into low-rank latents, ResidualQuant \citep{kim2026residualquant} quantizes cross-loop residuals to INT2, and FlashLoop \citep{yang2026flashloop} exploits cross-loop token sparsity. The first two compress after a full-depth prefill and thus save neither prefill FLOPs nor peak memory; \method{} removes deep prefix computation altogether.

\paragraph{KV eviction, sharing and sinks.} Token eviction and query-aware sparsity \citep{zhang2023h2o,xiao2024streamingllm,li2024snapkv,tang2024quest}, quantization \citep{liu2024kivi} and cross-layer sharing \citep{brandon2024cla,liu2024minicache,sun2024yoco} reduce KV in standard transformers. Orthogonal to model-internal KV compression, agent memory systems manage long-horizon context by partitioning and progressively merging external memory graphs \citep{wang2026memforest}. Our detector resembles SnapKV's query-guided selection, but we select tokens to \emph{deepen} rather than to keep. Attention sinks \citep{xiao2024streamingllm,sun2024massive,gu2025sink,barbero2025first} are known to be essential for streaming; we show that they also break cross-loop alignment and must be pinned.

\section{Limitations and Conclusion}
\label{sec:conclusion}

\paragraph{Limitations.} Our evaluation covers four public looped checkpoints up to 3.5B parameters, contexts up to 16K, and one GPU type; the 0.24--0.27 boundary rests on four models and a finite cut grid and should be re-checked on new architectures. The configuration was selected on the Ouro base models using the same diagnostic prompts on which the ablation is reported, and intervals are not corrected for multiple comparisons. Baselines are faithful re-implementations rather than official code. The benefit shrinks for short prompts, and on Huginn the full pipeline trades decode speed for accuracy relative to copy.

\paragraph{Conclusion.} Shallow-prefill KV reuse makes long-context inference with recurrent-depth LMs substantially cheaper, but only once the attention sink is anchored. \method{} pins four positions, aligns background KV with a virtual pre-RoPE scale-shift, and deepens only what the question needs, saving two-thirds of prefix memory and compute while preserving free-generation accuracy. A shared key-drift boundary across models tells practitioners when such alignment is needed at all.

\section*{Impact Statement}
This paper presents work whose goal is to advance the field of Machine Learning, specifically the inference efficiency of recurrent-depth language models. Reducing memory and compute per request can lower the energy cost and hardware barrier of deploying such models. As with any efficiency method, it may also make it cheaper to deploy language models for harmful purposes; \method{} does not change model capabilities or safety behavior beyond the small fidelity differences we report, and we encourage practitioners to re-validate safety-relevant behavior after applying any inference approximation.

\bibliography{references}
\bibliographystyle{icml2026}

\newpage
\appendix
\onecolumn

\section{Implementation Details}
\label{app:impl}

\begin{algorithm}[h]
  \caption{\method{} prefill and decoding for one request}
  \label{alg:sinkloop}
  \begin{algorithmic}[1]
    \STATE \textbf{Input:} prefix $x_{0:T}$, suffix (question) $y$, cut $\ub$, budget $\rho$, pins $\mathcal{P}=\{0,1,2,3\}$, calibrated maps $\{\alpha,\bb,\beta,\bd\}_{v,\ell,h}$
    \STATE Run loops $0,\dots,\ub$ on $x$ with dense causal attention; store $K^{(u,\ell)},V^{(u,\ell)}$ for $u\le\ub$ \hfill\COMMENT{shallow prefill}
    \STATE Run loop $\ub$ on $y$ against the shallow prefix KV; $s_t\leftarrow$ mean attention of $y$ to $t$ over heads, question tokens and the last $\lceil L/4\rceil$ layers
    \STATE $\mathcal{S}\leftarrow\mathrm{TopK}(s,\lceil\rho T\rceil)\cup\mathcal{P}$; \; $\mathcal{B}\leftarrow\{0,\dots,T{-}1\}\setminus\mathcal{S}$
    \STATE $\mathbf{x}\leftarrow \mathbf{h}^{(\ub)}_{\mathcal{S}}$ \hfill\COMMENT{states of selected tokens}
    \FOR{$v=\ub+1$ to $R-1$}
      \FOR{$\ell=1$ to $L$}
        \STATE $\mathbf{q},\bk,\bv\leftarrow$ projections of $\mathbf{x}$; store $(\bk,\bv)$ as patch $P^{(v,\ell)}$
        \STATE $\mathbf{x}\leftarrow$ layer update with \textsc{ThreeBlockAttn}$(\mathbf{q};\,\text{virtual }\mathcal{B}\text{ via \cref{eq:map}},\,P^{(v,\ell)},\,\varnothing)$
      \ENDFOR
    \ENDFOR
    \STATE Decode $y$ and generated tokens at full depth; at every deep layer use \textsc{ThreeBlockAttn}$(\mathbf{q};\,\text{virtual }\mathcal{B},\,P^{(v,\ell)},\,\text{own tail KV})$; at layers of loops $u\le\ub$ use the stored shallow KV for all prefix tokens
  \end{algorithmic}
\end{algorithm}

\paragraph{Calibration.} For each model we take 12 WikiText-2 documents truncated to 384 tokens and record, at 72 evenly spaced positions per document, the pre-RoPE keys, post-RoPE keys and values of every loop and layer. Every ninth position is held out; positions $<|\mathcal{P}|$ are excluded from fitting. For each deep loop $v>\ub$, layer $\ell$ and KV head we compute, over the retained tokens and head dimensions,
\begin{equation*}
\alpha = \sqrt{\frac{\mathrm{Var}[\tilde{\bk}^{(v)}]}{\mathrm{Var}[\tilde{\bk}^{(\ub)}]}},\qquad
\bb = \mathbb{E}[\tilde{\bk}^{(v)}]-\alpha\,\mathbb{E}[\tilde{\bk}^{(\ub)}],
\end{equation*}
and the analogous $(\beta,\bd)$ for values. Average coefficients are close to identity for keys (e.g., mean $\alpha=0.999$ on Ouro-1.4B) and slightly contractive for values ($\beta\approx0.96$), so the information lies mostly in the shifts. Fitting the same maps on in-domain text changes quality only marginally (\cref{app:maps}).

\paragraph{Detector.} Selection uses the question at the shallow loop, so it costs one shallow pass over the question. On Ouro-1.4B, Recall@10\% of gold evidence tokens is 0.501 with raw shallow keys and 0.494 with aligned keys (selection overlap 0.985), so alignment does not interfere with detection.

\paragraph{Kernel.} The prefill kernel processes a tile of $16$ query rows per program and iterates over the three key blocks (background of length $T$, patch of length $|\mathcal{S}|$, causal tail), maintaining the running maximum, normalizer and output of an online softmax. For background tiles it loads the shared $\cos/\sin$ rows for the tile's absolute positions, forms $\R_t\bb$ in registers and adds $\bq^\top\R_t\bb$ to the scaled logits; selected positions are masked out of the background so that each key contributes once. The value shift is applied as $\beta\,\mathbf{P}V+\mathrm{rowsum}(\mathbf{P})\,\bd^\top$ per tile. Decoding uses a split-KV kernel over the three blocks followed by a reduction launch. The kernel supports per-request prefix, patch and tail strides, so a batch contains independent requests of different lengths. Single-request and batched decoding produce identical first four greedy tokens on two real prompts of different lengths for every served configuration except Ouro-2.6B Full on long prompts, which we therefore score with batch size one.

\paragraph{Baseline implementations.} \emph{FlashLoop-norm} runs dense loops until the normalized state difference between consecutive loops is available (two loops on Ouro, four on Huginn), then updates only the 10\% of tokens with the largest normalized change and copies the rest. \emph{ResidualQuant} stores the last loop in BF16 and every other loop as an asymmetric INT2 residual with group size 32 after a fixed orthogonal Hadamard rotation. \emph{LLA} learns per-head loop latents with symmetric key/value width, initialized by SVD and refined by 60 AdamW steps of reconstruction distillation. Both post-hoc methods run a full-depth prefill before encoding, which explains their 0\% FLOP savings and transient peak.

\section{Full Ablation Study on Ouro-2.6B}
\label{app:ladder}

\Cref{tab:ladder} lists every variant we explored on Ouro-2.6B (80 prompts). ``Post-RoPE''/``Pre-RoPE'' place the key shift after/before RoPE; ``Logit-fit'' fits $(\alpha,\bb)$ by ridge regression to deep-loop logits of calibration queries; ``log-$Z$'' adds a per-head log-partition correction to background logits; ``cancel $\mathbf{q}^\top\mathbf{b}$'' keeps $\alpha$ but removes the logit contribution of $\bb$; ``Without lazy deepening'' keeps only the pinned positions at full depth. Pinning a single position (pin~1, post- or pre-RoPE) recovers nearly all of the pin-4 gain on this model.

\begin{table}[h]
  \caption{All ablation variants on Ouro-2.6B (ALL, 80 prompts). LP: mean log-probability of gold answer tokens under teacher forcing; EM: exact match of greedy answer tokens; Sel.: realized share of deepened prefix tokens (\%).}
  \label{tab:ladder}
  \centering
  \small
  \begin{tabular}{lcccc}
    \toprule
    Configuration & KL to Full $\downarrow$ & LP $\uparrow$ & EM & Sel. (\%) \\
    \midrule
    \multicolumn{5}{l}{\textit{With 10\% lazy deepening}} \\
Post-RoPE, no pin & 0.701 {\scriptsize[0.615, 0.790]} & -1.018 {\scriptsize[-1.261, -0.790]} & 0.412 & 9.990 \\
Post-RoPE, pin 1 & 0.171 {\scriptsize[0.151, 0.193]} & -0.967 {\scriptsize[-1.208, -0.735]} & 0.412 & 10.095 \\
Post-RoPE, pin 4 & 0.168 {\scriptsize[0.148, 0.190]} & -0.970 {\scriptsize[-1.210, -0.738]} & 0.412 & 10.170 \\
Pre-RoPE, no pin & 0.419 {\scriptsize[0.367, 0.470]} & -0.862 {\scriptsize[-1.085, -0.650]} & 0.438 & 9.990 \\
Pre-RoPE, pin 1 & 0.176 {\scriptsize[0.154, 0.200]} & -0.962 {\scriptsize[-1.201, -0.731]} & 0.388 & 10.095 \\
\rowcolor{oursbg} Pre-RoPE, pin 4 (\method{}) & 0.172 {\scriptsize[0.152, 0.195]} & -0.968 {\scriptsize[-1.208, -0.736]} & 0.388 & 10.170 \\
Logit-fit, no pin & 0.310 {\scriptsize[0.245, 0.390]} & -1.245 {\scriptsize[-1.528, -0.953]} & 0.300 & 9.990 \\
Logit-fit, pin 4 & 0.255 {\scriptsize[0.200, 0.318]} & -1.071 {\scriptsize[-1.323, -0.818]} & 0.375 & 10.170 \\
Post-RoPE, pin 4 + log-$Z$ & 0.170 {\scriptsize[0.150, 0.192]} & -0.947 {\scriptsize[-1.175, -0.727]} & 0.425 & 10.170 \\
Pre-RoPE, pin 4 + log-$Z$ & 0.178 {\scriptsize[0.157, 0.201]} & -0.964 {\scriptsize[-1.201, -0.735]} & 0.412 & 10.170 \\
Post-RoPE, pin 4, cancel $\mathbf{q}^\top\mathbf{b}$ & 0.354 {\scriptsize[0.312, 0.403]} & -0.859 {\scriptsize[-1.026, -0.694]} & 0.438 & 10.170 \\
\midrule
\multicolumn{5}{l}{\textit{Without lazy deepening}} \\
Post-RoPE, no pin & 0.991 {\scriptsize[0.882, 1.108]} & -1.802 {\scriptsize[-2.202, -1.433]} & 0.350 & 0.000 \\
Post-RoPE, pin 1 & 0.516 {\scriptsize[0.472, 0.563]} & -1.478 {\scriptsize[-1.823, -1.162]} & 0.338 & 0.104 \\
Post-RoPE, pin 4 & 0.362 {\scriptsize[0.330, 0.396]} & -1.189 {\scriptsize[-1.440, -0.936]} & 0.275 & 0.417 \\
Pre-RoPE, pin 4 & 0.355 {\scriptsize[0.323, 0.390]} & -1.129 {\scriptsize[-1.378, -0.885]} & 0.300 & 0.417 \\
\midrule
\multicolumn{5}{l}{\textit{Baselines \& oracle}} \\
Shallow copy ($u{=}1$) & 0.100 {\scriptsize[0.087, 0.114]} & -1.556 {\scriptsize[-1.888, -1.230]} & 0.263 & -- \\
FlashLoop-norm (10\%) & 0.076 {\scriptsize[0.067, 0.087]} & -1.504 {\scriptsize[-1.820, -1.199]} & 0.225 & -- \\
ResidualQuant (INT2) & 0.042 {\scriptsize[0.030, 0.055]} & -1.489 {\scriptsize[-1.764, -1.218]} & 0.050 & -- \\
Oracle deep KV for selected & 0.085 {\scriptsize[0.071, 0.101]} & -1.038 {\scriptsize[-1.286, -0.796]} & 0.425 & -- \\
    \bottomrule
  \end{tabular}
\end{table}

\paragraph{Sink mass across configurations.} At the last loop and layer of Ouro-2.6B, the question's attention on positions $\{0\},\{1,2,3\}$ is $0.555/0.001$ for Full, $0.026/0.407$ for unpinned post-RoPE alignment, $0.037/0.397$ for unpinned pre-RoPE alignment, $0.005/0.553$ for unpinned logit-fit, and $0.562$--$0.570/0.001$ for every pinned configuration. Neither moving the shift before RoPE nor fitting logits directly repairs the sink; only pinning does.

\section{Copy-Compatibility Boundary}
\label{app:boundary}

\Cref{tab:boundary} reports, for 20 stratified prompts (five per regime), the KL of copying loop-$u$ KV into all deeper loops for every prefix token (``all'') or only for distractor spans (``dist''), together with the relative Frobenius drift of the full hidden state and of the post-RoPE keys from loop $u$ to $u+1$ (keys pooled over layers by summing squared norms). $\ustar$ is the first measured $u$ with all-KL $<0.2$ and dist-KL $<0.02$.

\begin{table}[h]
  \caption{Copy-compatibility trajectories. Rows with $^\ast$ mark $\ustar$. Intervals: 3{,}000-sample stratified bootstrap.}
  \label{tab:boundary}
  \centering
  \small
  \begin{tabular}{llcccc}
    \toprule
    Model & $u$ & all-KL & dist-KL & state drift & key drift \\
    \midrule
    Ouro-1.4B & 0 & 0.993 {\scriptsize[0.812, 1.178]} & 0.374 {\scriptsize[0.276, 0.471]} & 0.711 & 0.457 \\
\rowcolor{oursbg}  & 1$^\ast$ & 0.030 {\scriptsize[0.022, 0.040]} & 0.001 {\scriptsize[0.000, 0.002]} & 0.428 & 0.243 \\
 & 2 & 0.006 {\scriptsize[0.004, 0.008]} & 0.000 {\scriptsize[0.000, 0.000]} & 0.236 & 0.163 \\
\midrule
Ouro-2.6B & 0 & 2.312 {\scriptsize[1.937, 2.675]} & 0.784 {\scriptsize[0.609, 0.963]} & 0.665 & 0.420 \\
\rowcolor{oursbg}  & 1$^\ast$ & 0.110 {\scriptsize[0.087, 0.137]} & 0.001 {\scriptsize[0.001, 0.002]} & 0.375 & 0.245 \\
 & 2 & 0.011 {\scriptsize[0.008, 0.014]} & 0.000 {\scriptsize[0.000, 0.000]} & 0.198 & 0.168 \\
\midrule
Ouro-2.6B-Thinking & 0 & 2.156 {\scriptsize[1.708, 2.617]} & 0.418 {\scriptsize[0.293, 0.563]} & 0.637 & 0.450 \\
\rowcolor{oursbg}  & 1$^\ast$ & 0.087 {\scriptsize[0.056, 0.131]} & 0.001 {\scriptsize[0.000, 0.001]} & 0.370 & 0.266 \\
 & 2 & 0.026 {\scriptsize[0.006, 0.058]} & 0.000 {\scriptsize[0.000, 0.000]} & 0.220 & 0.177 \\
\midrule
Huginn-3.5B & 0 & 1.728 {\scriptsize[1.420, 2.041]} & 0.017 {\scriptsize[0.010, 0.024]} & 0.915 & 0.523 \\
 & 1 & 1.222 {\scriptsize[1.047, 1.382]} & 0.010 {\scriptsize[0.005, 0.016]} & 0.735 & 0.422 \\
 & 2 & 0.505 {\scriptsize[0.377, 0.642]} & 0.010 {\scriptsize[0.005, 0.018]} & 0.630 & 0.339 \\
\rowcolor{oursbg}  & 3$^\ast$ & 0.163 {\scriptsize[0.104, 0.233]} & 0.005 {\scriptsize[0.001, 0.009]} & 0.528 & 0.270 \\
 & 5 & 0.056 {\scriptsize[0.042, 0.071]} & 0.003 {\scriptsize[0.001, 0.004]} & 0.353 & 0.178 \\
 & 7 & 0.028 {\scriptsize[0.016, 0.041]} & 0.002 {\scriptsize[0.001, 0.003]} & 0.241 & 0.123 \\
 & 11 & 0.004 {\scriptsize[0.003, 0.005]} & 0.000 {\scriptsize[0.000, 0.000]} & 0.119 & 0.060 \\
    \bottomrule
  \end{tabular}
\end{table}

\section{Alignment Map Families}
\label{app:maps}

\Cref{tab:maps} compares map families on Ouro-1.4B (80 prompts, cut $\ub=0$, no pinning, post-RoPE), calibrated either on WikiText or on held-out in-domain documents. ``Dist/Ev/All LP'' apply the map only to distractor spans, only to evidence spans, or to all prefix tokens (no deepening); ``Lazy'' combines the map with top-10\% deepening. Higher-capacity maps reconstruct calibration KV better but generalize worse, especially on evidence tokens. Using only the key map or only the value map is clearly worse than mapping both.

\begin{table}[h]
  \caption{Map families on Ouro-1.4B. LP: mean gold log-probability (higher is better); KL to Full (lower is better).}
  \label{tab:maps}
  \centering
  \small
  \begin{tabular}{llcccccc}
    \toprule
    Calibration & Map & Dist LP & Ev LP & All LP & Lazy LP & Lazy EM & Lazy KL \\
    \midrule
    WikiText & Pure scale & -1.004 & -1.202 & -1.490 & -1.547 & 0.400 & 0.709 \\
WikiText & Pure shift & -0.789 & -0.937 & -1.909 & -1.013 & 0.362 & 0.379 \\
\rowcolor{oursbg} WikiText & Scale-shift & -0.786 & -1.052 & -2.073 & -0.932 & 0.412 & 0.352 \\
WikiText & Diagonal & -0.764 & -2.149 & -2.439 & -1.279 & 0.425 & 0.509 \\
WikiText & Low-rank (rank 32) & -0.775 & -1.665 & -2.652 & -1.146 & 0.463 & 0.460 \\
WikiText & Ridge regression & -0.764 & -2.266 & -2.757 & -1.393 & 0.412 & 0.646 \\
\midrule
In-domain & Pure scale & -0.986 & -1.195 & -1.460 & -1.535 & 0.350 & 0.693 \\
In-domain & Pure shift & -0.788 & -0.874 & -1.798 & -1.089 & 0.412 & 0.328 \\
\rowcolor{oursbg} In-domain & Scale-shift & -0.783 & -0.979 & -1.953 & -0.981 & 0.450 & 0.319 \\
In-domain & Diagonal & -0.761 & -1.936 & -2.169 & -1.233 & 0.412 & 0.473 \\
In-domain & Low-rank (rank 32) & -0.770 & -1.395 & -2.354 & -1.149 & 0.362 & 0.326 \\
In-domain & Ridge regression & -0.768 & -1.843 & -2.299 & -1.320 & 0.438 & 0.507 \\
    \bottomrule
  \end{tabular}
\end{table}

\paragraph{Numerical equivalence of zero materialization.} With random inputs in FP32, the three-block kernel's maximum absolute output error against an explicitly materialized reference is $6.46\times10^{-7}$, the maximum block-mass error $1.79\times10^{-7}$, and the output-distribution KL $3.89\times10^{-15}$. On real models in BF16 the KL between materialized and virtual background is $3.4\times10^{-4}$ to $6.4\times10^{-4}$ across the four models. Sequential (token-by-token) replays of pinned configurations on eight prompts agree with the packed evaluation to within $0.005$ (post-RoPE) and $0.012$ (pre-RoPE) absolute KL.

\section{Free-Generation Details}
\label{app:quality}

\paragraph{Protocol.} LongBench prompts follow the official templates inserted into each checkpoint's native user/assistant chat template, with generation stopped at the end-of-turn token or the task's official length limit; inputs that exceed the context limit are truncated in the middle as in LongBench. Answers are scored on the full response with the official F1. Huginn-3.5B is evaluated with contexts truncated to 4K. Variable-tracking instances share a fixed variable graph across lengths and are padded with neutral text; recall is the fraction of the four target variables that appear in the output. GSM8K uses strict extraction of the final number, so malformed answers count as errors. Batched generation is used only for configurations whose single-request and batched outputs agree on the first four greedy tokens of two test prompts; otherwise the configuration is scored with batch size one (this applied only to Ouro-2.6B Full on long tasks).

\begin{table}[h]
  \caption{LongBench F1 per task (100 questions each) with 95\% bootstrap intervals.}
  \label{tab:longbench}
  \centering
  \small
  \begin{tabular}{llcccc}
    \toprule
    Model & Method & HotpotQA & 2WikiMQA & MuSiQue & Macro \\
    \midrule
    Ouro-1.4B & Full & 0.295 {\scriptsize[0.221, 0.372]} & 0.134 {\scriptsize[0.086, 0.191]} & 0.079 {\scriptsize[0.042, 0.120]} & 0.169 {\scriptsize[0.135, 0.204]} \\
 & Shallow copy & 0.179 {\scriptsize[0.115, 0.247]} & 0.100 {\scriptsize[0.055, 0.155]} & 0.027 {\scriptsize[0.009, 0.053]} & 0.102 {\scriptsize[0.074, 0.133]} \\
 & FlashLoop-norm & 0.163 {\scriptsize[0.100, 0.230]} & 0.086 {\scriptsize[0.047, 0.134]} & 0.042 {\scriptsize[0.020, 0.071]} & 0.097 {\scriptsize[0.071, 0.126]} \\
\rowcolor{oursbg}  & \method{} & 0.310 {\scriptsize[0.235, 0.389]} & 0.148 {\scriptsize[0.096, 0.207]} & 0.075 {\scriptsize[0.044, 0.111]} & 0.178 {\scriptsize[0.144, 0.212]} \\
\midrule
Ouro-2.6B & Full & 0.413 {\scriptsize[0.331, 0.502]} & 0.323 {\scriptsize[0.238, 0.412]} & 0.209 {\scriptsize[0.146, 0.277]} & 0.315 {\scriptsize[0.270, 0.363]} \\
 & Shallow copy & 0.353 {\scriptsize[0.267, 0.439]} & 0.322 {\scriptsize[0.235, 0.412]} & 0.164 {\scriptsize[0.108, 0.224]} & 0.280 {\scriptsize[0.235, 0.325]} \\
 & FlashLoop-norm & 0.356 {\scriptsize[0.277, 0.442]} & 0.306 {\scriptsize[0.224, 0.395]} & 0.190 {\scriptsize[0.129, 0.252]} & 0.284 {\scriptsize[0.240, 0.329]} \\
 & ResidualQuant & 0.278 {\scriptsize[0.205, 0.353]} & 0.234 {\scriptsize[0.168, 0.305]} & 0.152 {\scriptsize[0.104, 0.210]} & 0.221 {\scriptsize[0.185, 0.260]} \\
 & LLA & 0.320 {\scriptsize[0.241, 0.398]} & 0.222 {\scriptsize[0.155, 0.293]} & 0.153 {\scriptsize[0.102, 0.210]} & 0.232 {\scriptsize[0.193, 0.271]} \\
\rowcolor{oursbg}  & \method{} & 0.385 {\scriptsize[0.299, 0.473]} & 0.337 {\scriptsize[0.253, 0.423]} & 0.200 {\scriptsize[0.139, 0.269]} & 0.308 {\scriptsize[0.263, 0.353]} \\
\midrule
Ouro-2.6B-Thinking & Full & 0.363 {\scriptsize[0.278, 0.449]} & 0.680 {\scriptsize[0.589, 0.764]} & 0.204 {\scriptsize[0.137, 0.281]} & 0.416 {\scriptsize[0.369, 0.463]} \\
 & Shallow copy & 0.358 {\scriptsize[0.269, 0.445]} & 0.609 {\scriptsize[0.513, 0.695]} & 0.157 {\scriptsize[0.098, 0.226]} & 0.375 {\scriptsize[0.327, 0.423]} \\
 & FlashLoop-norm & 0.350 {\scriptsize[0.264, 0.439]} & 0.598 {\scriptsize[0.500, 0.686]} & 0.182 {\scriptsize[0.119, 0.253]} & 0.377 {\scriptsize[0.330, 0.423]} \\
\rowcolor{oursbg}  & \method{} & 0.334 {\scriptsize[0.250, 0.418]} & 0.659 {\scriptsize[0.567, 0.745]} & 0.183 {\scriptsize[0.117, 0.259]} & 0.392 {\scriptsize[0.346, 0.439]} \\
\midrule
Huginn-3.5B & Full & 0.212 {\scriptsize[0.142, 0.287]} & 0.175 {\scriptsize[0.110, 0.246]} & 0.058 {\scriptsize[0.029, 0.091]} & 0.148 {\scriptsize[0.114, 0.184]} \\
 & Shallow copy & 0.194 {\scriptsize[0.131, 0.267]} & 0.196 {\scriptsize[0.125, 0.269]} & 0.048 {\scriptsize[0.025, 0.077]} & 0.146 {\scriptsize[0.112, 0.180]} \\
 & FlashLoop-norm & 0.198 {\scriptsize[0.132, 0.272]} & 0.215 {\scriptsize[0.141, 0.291]} & 0.059 {\scriptsize[0.031, 0.096]} & 0.157 {\scriptsize[0.120, 0.194]} \\
\rowcolor{oursbg}  & \method{} & 0.240 {\scriptsize[0.167, 0.316]} & 0.195 {\scriptsize[0.126, 0.270]} & 0.041 {\scriptsize[0.023, 0.062]} & 0.158 {\scriptsize[0.123, 0.194]} \\
    \bottomrule
  \end{tabular}
\end{table}

\begin{table}[h]
  \caption{GSM8K with Ouro-2.6B-Thinking (200 problems, 1{,}024-token budget). ``Completed'' counts responses that stop before the budget.}
  \label{tab:gsm8k}
  \centering
  \small
  \begin{tabular}{lcccc}
    \toprule
    Method & Pass@1 (\%) & Pass@1 on completed (\%) & Mean generated / thinking tokens & Hit budget \\
    \midrule
    Full & 86.0 {\scriptsize[81.0, 90.5]} & 98.3 (172/175) & 612.1 / 532.4 & 25 (12.5\%) \\
Shallow copy & 82.5 {\scriptsize[77.0, 87.5]} & 98.8 (165/167) & 609.7 / 544.9 & 33 (16.5\%) \\
FlashLoop-norm & 86.0 {\scriptsize[81.0, 90.5]} & 98.8 (171/173) & 599.2 / 539.2 & 27 (13.5\%) \\
\rowcolor{oursbg} \method{} & 80.5 {\scriptsize[75.0, 86.0]} & 98.2 (161/164) & 629.4 / 559.6 & 36 (18.0\%) \\
    \bottomrule
  \end{tabular}
\end{table}

\paragraph{Where \method{} trails Full.} Over the 17 task-level comparisons (12 LongBench tasks, four VT settings, GSM8K), \method{}'s point estimate is below Full on 11, but the paired interval lies entirely below zero only for GSM8K. Against shallow copy and FlashLoop-norm, \method{} trails on 4 of 17 point estimates each (Thinking-HotpotQA, Huginn-2WikiMQA, Huginn-MuSiQue and GSM8K), with the interval below zero only for GSM8K versus FlashLoop-norm.

\section{Serving Details}
\label{app:serving}

Every request in a batch has its own prefix, selection, patch and generation history. Each configuration generates 32 tokens after one warm-up run and three timed runs; time-to-first-token (TTFT) includes input transfer, prefix processing, selection, question processing and the first token, and decode throughput counts the 31 tokens after the first. Peak memory is the CUDA \texttt{max\_memory\_allocated} including model weights. The batch is increased until the first out-of-memory failure; we report the largest successful batch.

\begin{table}[h]
  \caption{Serving on one A800-40GB. Max batch: largest batch before the first OOM. Decode and total throughput (tokens/s) at the max batch; TTFT (ms, median) and peak memory (GiB) at batch 1 and at the max batch.}
  \label{tab:serving}
  \centering
  \small
  \resizebox{\textwidth}{!}{%
  \begin{tabular}{llcccccc}
    \toprule
    Workload & Method & Max batch & Decode tok/s & Total tok/s & TTFT@1 & Peak@1 & Peak@max \\
    \midrule
    Ouro-2.6B-Thinking, 3.5K & Full & 6 & 32.93 & 2270 & 885 & 10.40 & 37.48 \\
 & Shallow copy & 12 & 58.13 & 4208 & 537 & 7.80 & 38.72 \\
 & FlashLoop-norm & 11 & 56.48 & 3832 & 645 & 7.94 & 37.50 \\
 & ResidualQuant & 5 & 25.05 & 1715 & 1103 & 11.08 & 35.43 \\
 & LLA & 5 & 13.84 & 1210 & 941 & 12.01 & 38.59 \\
 & \method{} (post-RoPE) & 19 & 98.31 & 6157 & 564 & 6.78 & 38.94 \\
\rowcolor{oursbg}  & \method{} (pre-RoPE) & 19 & 98.09 & 5605 & 595 & 6.78 & 38.94 \\
\midrule
Ouro-2.6B-Thinking, 8K & Full & 2 & 9.74 & 1683 & 1847 & 17.43 & 29.86 \\
 & Shallow copy & 5 & 24.52 & 3931 & 1019 & 11.45 & 37.26 \\
 & FlashLoop-norm & 5 & 27.33 & 3725 & 1308 & 11.71 & 38.58 \\
 & ResidualQuant & 2 & 9.85 & 1542 & 2332 & 18.97 & 32.95 \\
 & LLA & 2 & 5.95 & 1155 & 2056 & 20.63 & 35.89 \\
 & \method{} (post-RoPE) & 8 & 38.99 & 5125 & 1103 & 9.00 & 36.98 \\
\rowcolor{oursbg}  & \method{} (pre-RoPE) & 8 & 40.38 & 4392 & 1383 & 9.00 & 36.98 \\
\midrule
Huginn-3.5B, 3.5K & Full & 5 & 58.94 & 2063 & 1309 & 12.17 & 34.22 \\
 & Shallow copy & 14 & 120.16 & 5730 & 448 & 8.82 & 36.81 \\
 & FlashLoop-norm & 14 & 118.61 & 4635 & 609 & 8.82 & 36.81 \\
 & ResidualQuant & 5 & 38.71 & 1610 & 1544 & 12.59 & 36.28 \\
 & LLA & 4 & 5.31 & 497 & 1527 & 13.62 & 33.03 \\
 & \method{} (post-RoPE) & 14 & 118.31 & 4591 & 631 & 8.82 & 36.82 \\
\rowcolor{oursbg}  & \method{} (pre-RoPE) & 14 & 94.44 & 3825 & 730 & 8.82 & 36.82 \\
    \bottomrule
  \end{tabular}}
\end{table}

\paragraph{Pre- versus post-RoPE overhead.} Measured at equal batch size with alternating order, the pre-RoPE variant adds $+5.5\%$ to $+20.5\%$ TTFT on Ouro-2.6B-Thinking at 3.5K, $+25.3\%$ to $+36.5\%$ at 8K, and $+15.8\%$ to $+18.0\%$ on Huginn-3.5B. Per-token decode latency changes by $+0.2\%$ to $+1.5\%$ at 3.5K (one outlier of $+11.2\%$ at batch 18), by $-11.2\%$ to $+0.5\%$ at 8K, and by $-1.7\%$ to $+25.3\%$ on Huginn, where the overhead grows with batch size because the rotation is repeated in each of the 16 recurrent iterations.

\section{Reproducibility and Compute}
\label{app:repro}

All experiments were executed on a single NVIDIA A800-40GB GPU: the full evaluation suite required 9.7 GPU-hours end to end (22.7 minutes of mechanistic diagnostics, 494 minutes of free generation, and 65 minutes of throughput sweeps). Every result file, together with the code and dataset manifests, is covered by a SHA-256 checksum manifest. Datasets are the official LongBench and GSM8K test splits (first 100 or 200 items) and fixed-seed VT instances; all identifiers are released with the code. We will release code, calibration coefficients, and per-example predictions upon publication.

\end{document}